\pdfoutput=1
\documentclass[10pt,twocolumn,letterpaper]{article}

\usepackage[pagenumbers]{cvpr}

\def\isArxivVersion{}

\graphicspath{{figures/}}

\usepackage{multirow}

\newcommand{\TODO}[1]{\textbf{\color{red}[TODO: #1]}}

\usepackage{cuted}
\usepackage{caption}
\usepackage{booktabs}

\renewcommand{\TODO}[1]{}

\definecolor{cvprblue}{rgb}{0.21,0.49,0.74}
\usepackage[breaklinks,colorlinks,allcolors=cvprblue,hyperfootnotes=false]{hyperref}

\title{AmodalMate: Amodal 3D Completion for Assembly via Mating-Guided Interface Repair}

\author{%
  Hongxing Fan\textsuperscript{1,2}\quad
  Zhe Huang\textsuperscript{1,2}\quad
  Xiaofan Wang\textsuperscript{3}\quad
  Chaoyan Hu\textsuperscript{4}\quad
  Lu Sheng\textsuperscript{3,}\thanks{Corresponding author.} \\[4pt]
  {\normalsize \textsuperscript{1}Artificial Intelligence Research Institute, Central University of Finance and Economics} \\[-1pt]
  {\normalsize \textsuperscript{2}Beijing Key Laboratory of Artificial Intelligence in Finance} \\[-1pt]
  {\normalsize \textsuperscript{3}School of Software, Beihang University \quad \textsuperscript{4}College of Artificial Intelligence, Shenyang Aerospace University}
}

\makeatletter
\let\@oldmaketitle\@maketitle
\renewcommand{\@maketitle}{%
  \@oldmaketitle
  \vspace{-16pt}%
  \begingroup
    \centering
    \includegraphics[width=\textwidth]{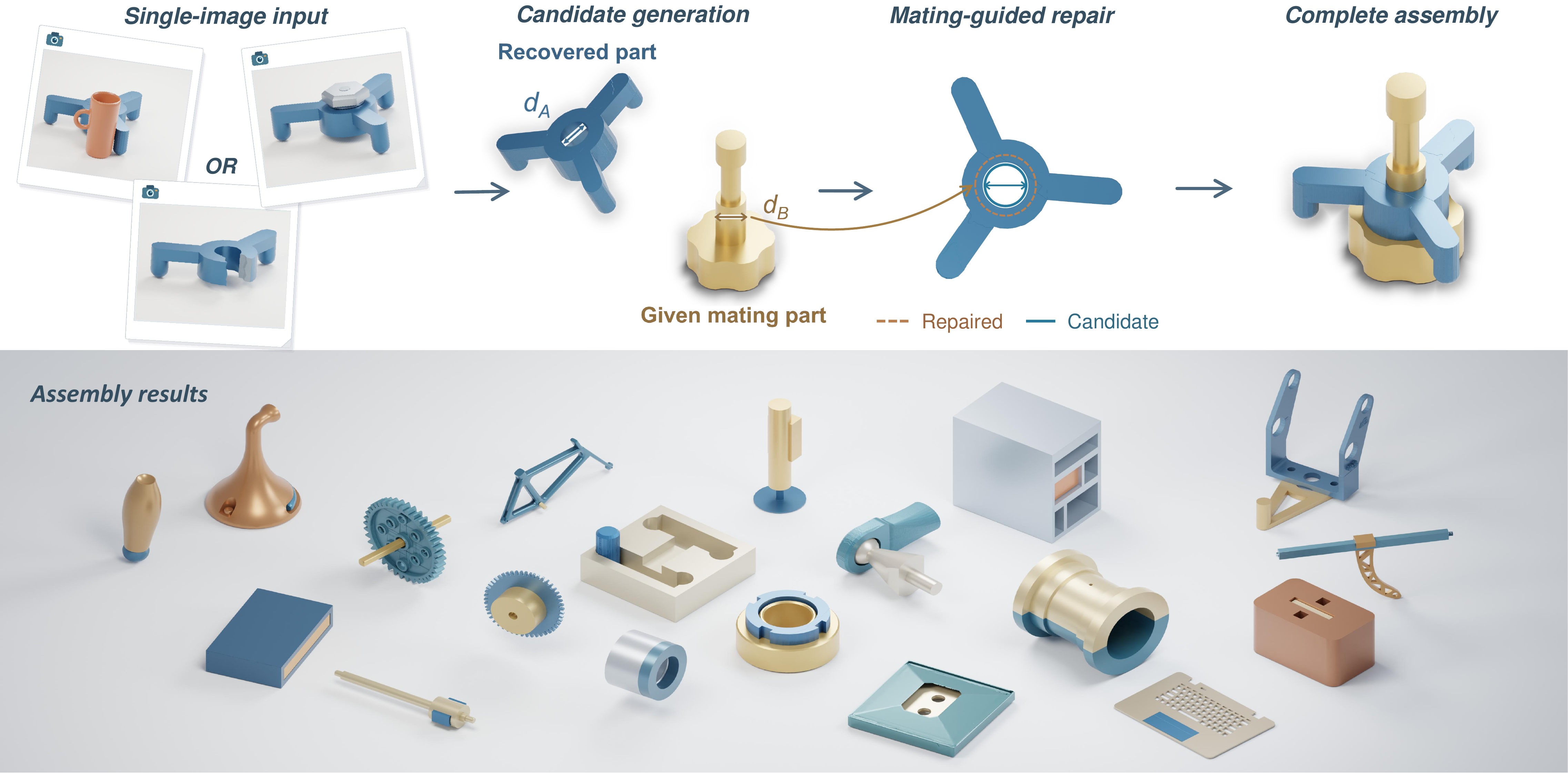}\par
    \captionsetup{hypcap=false}%
    \captionof{figure}{%
      \textbf{Amodal 3D completion for assembly.}
      From a single image where the mating interface is occluded, AmodalMate
      generates a 3D candidate and repairs its hidden interface to fit a given
      mating part (top), producing assemblies across diverse parts (bottom).
    }%
    \label{fig:teaser}%
    \captionsetup{hypcap=true}%
  \par\endgroup
  \vspace{6pt}%
}
\makeatother

\begin{document}
\maketitle

\begin{abstract}
Amodal 3D completion aims to recover the complete 3D geometry of a partially occluded object from a single image.
For parts in an assembly, visual plausibility alone is insufficient: when the hidden region contains the mating interface, even small geometric errors can prevent two parts from fitting together.
We formulate amodal 3D completion for assembly, where the completed part must both match the visible evidence and fit a mating part whose complete 3D geometry is given.
We propose AmodalMate, an agentic framework that uses the mating part to recover the hidden interface rather than relying solely on generic shape priors.
It first generates a 3D candidate with pretrained 2D amodal completion and image-to-3D models.
AmodalMate then performs mating-guided interface repair by diagnosing the candidate against the mating part, deciding whether to create, reshape, or reposition the interface, or to correct the upstream stage that introduced the error, implementing the repair as a geometry program, and verifying the fit by trial assembly.
To avoid solving recurring defects from scratch, it distills verified repair programs into a reusable skill library and adapts them to new parts without updating model weights.
We further construct a benchmark of mechanical part pairs with partially to completely occluded mating interfaces.
Experiments show that AmodalMate substantially improves both reconstruction quality and assembly success over pipelines that combine existing amodal 3D completion and assembly methods, while nearly eliminating interpenetration between the assembled parts.
\ifdefined\isArxivVersion
Project page: \url{https://huanngzhe.github.io/AmodalMate/}.
\fi
\end{abstract}

\section{Introduction}
\label{sec:intro}

Amodal completion~\cite{kanizsa1979organization}, which infers the complete shape and appearance of a partially occluded object, has advanced rapidly with generative models:
diffusion-based methods complete occluded objects in 2D~\cite{ozguroglu2024pix2gestalt,xu2024amodal,ao2025openworld,fan2025multiagent},
image-to-3D models lift the completed images to 3D assets~\cite{zhang2024clay,wu2024direct3d,xiang2025trellis,hunyuan3d2025hunyuan3d2,li2025triposg,xiang2025trellis2},
and occlusion-aware 3D models recover complete geometry directly in 3D~\cite{wu2025amodal3r,huang2025midi,sam3dteam2025sam3d,zhou2026gena3d,chen2026nova3r}.
Yet for mechanical parts, visual plausibility alone is insufficient: even small geometric errors at mating interfaces such as non-circular sockets, slots, and profiled cavities can prevent assembly~\cite{luo2025physpart}.
In practice, these interfaces may be unobserved in a single image: occluded by adjacent components or self-occluded.
For such a part, the image constrains its visible regions, while the known geometry of its mating part constrains the unobserved interface.
This motivates \emph{amodal 3D completion for assembly}: recovering a complete 3D part from a single image and the geometry of its mating part, consistent with the visible evidence and assemblable with its counterpart (\cref{fig:teaser}).

Existing methods fall short in this setting.
Amodal completion methods~\cite{ozguroglu2024pix2gestalt,wu2025amodal3r,sam3dteam2025sam3d,zhou2026gena3d} use the image but ignore the mating part.
Methods that do consider the mating part miss other requirements: assembly methods~\cite{willis2022joinable,sun2025rpf,lee2025combinative} assume complete geometry and only estimate poses, SNAP3D~\cite{snap3d2026} adds connectors rather than conforming to a fixed counterpart, and PhysPart~\cite{luo2025physpart} generates parts without image evidence.
Pairing amodal completion with pose estimation leaves interface errors untouched, so the generated geometry must be repaired to fit the mating part.
Yet no single repair rule suffices, as these errors take different forms and arise at different stages:
the interface may be absent, as when a hole is omitted in 2D completion or lost in 3D generation;
mis-sized or misplaced, as when a slot or bore is too wide, too narrow, or offset;
or malformed, as when duplicated inner shells from 3D generation corrupt the surrounding geometry.
Subtracting the mating part, for example, requires an accurate pose, only removes material without closing oversized gaps or fixing broken shells, and may carve into the visible geometry.

We present \emph{AmodalMate}, an agentic framework that grounds hidden-interface recovery in the mating part rather than relying on shape priors alone or a fixed repair rule.
It first generates a 3D candidate via pretrained 2D amodal completion and image-to-3D models.
Role-specialized agents then perform \emph{mating-guided interface repair} through executable geometry programs.
Guided by programmatic diagnosis, they create an absent feature, reshape a mis-sized one, or reposition a misplaced one within a bounded region to match the mating part.
For a malformed interface, they trace the error upstream to correct the stage that introduced it.
A repair is accepted only if the updated part passes trial assembly while remaining consistent with the visible evidence.
Without updating model weights, AmodalMate distills verified repair programs into a reusable skill library, from which agents retrieve and adapt solutions to new parts~\cite{wang2023voyager,dynamicskills2026}.

To evaluate this task, we construct a benchmark of 100 part pairs from the Fusion 360 Gallery Assembly Dataset~\cite{willis2022joinable}, in which occlusion is placed directly over the mating interface, from partial to complete coverage.
Experiments show that AmodalMate substantially improves reconstruction quality and assembly success over pipelines combining amodal completion and assembly, while nearly eliminating interpenetration between the assembled parts.

In summary, our contributions are as follows:
\begin{itemize}
  \item We introduce amodal 3D completion for assembly, where the completed part must both match the visible evidence and fit a given mating part, and construct a benchmark with interface-centric occlusion.
  \item We propose AmodalMate, an agentic framework for mating-guided interface repair that combines programmatic diagnosis with local or upstream geometry correction and distills verified repair programs into a reusable skill library.
  \item Experiments demonstrate substantial gains in reconstruction quality and assembly success over completion-assembly baselines while nearly eliminating interpenetration, even when the interface is completely occluded.
\end{itemize}

\section{Related Work}
\label{sec:related}

\subsection{Amodal Completion}
\label{sec:rel-amodal}

Amodal completion infers the full shape and appearance of partially occluded objects.
Early work predicts amodal masks that cover both the visible and occluded regions of an object~\cite{zhu2017amodal,qi2019amodal}, while recent methods also synthesize the hidden appearance with pretrained generative models.
In 2D, pix2gestalt~\cite{ozguroglu2024pix2gestalt} fine-tunes a diffusion model to synthesize whole objects, whereas training-free methods use progressive mixed-context diffusion~\cite{xu2024amodal}, text-guided object selection and inpainting~\cite{ao2025openworld}, or multi-agent reasoning to guide inpainting~\cite{fan2025multiagent}.
Two-stage methods complete the object in 2D~\cite{ozguroglu2024pix2gestalt,ardelean2025gen3dsr,agarwal2025scenecomplete} and then lift it to 3D with an image-to-3D model~\cite{zhang2024clay,wu2024direct3d,xiang2025trellis,hunyuan3d2025hunyuan3d2,li2025triposg,xiang2025trellis2}.
Other methods infer occluded geometry directly in 3D: Amodal3R~\cite{wu2025amodal3r} conditions a 3D latent generator on visibility and occlusion masks, and SAM 3D Objects~\cite{sam3dteam2025sam3d} reconstructs objects from single cluttered images.
GENA3D~\cite{zhou2026gena3d} combines 2D completions with partial stereo geometry, while further frameworks fuse multimodal or multi-view inputs under occlusion~\cite{siddiqui2026shaper,hu2026axolotl3d}.
Amodal 3D recovery also extends to scene reconstruction~\cite{huang2025midi,yao2025cast,chen2026nova3r,li2026lari,ngo2026volfill} and part decomposition~\cite{chen2025partgen,yang2026holopart}.
Beyond image evidence, Zhu~\etal~\cite{zhu2026contactgen3d} guide occluded 3D generation with sparse contact points from physical interaction.
However, neither image priors nor sparse contact points enforce geometric compatibility with a fixed mating solid.
AmodalMate instead uses the complete geometry of a given mating part to guide local or upstream geometry correction while preserving the visible geometry, and verifies the result by trial assembly.

\subsection{Part Assembly}
\label{sec:rel-assembly}

Assembly methods determine how given parts fit together.
AutoMate~\cite{jones2021automate} and JoinABLe~\cite{willis2022joinable} predict mating constraints or joints between CAD parts, Li~\etal~\cite{li2020learning} predict part poses from an image of the assembled object, and Neural Shape Mating~\cite{chen2022neural} predicts poses that tightly mate two point clouds.
Rectified Point Flow~\cite{sun2025rpf} recovers part poses from a learned point-wise flow toward the assembled shape, and CMNet~\cite{lee2025combinative} matches complementary surface regions so that parts interlock.
Pose estimation alone, however, cannot correct errors in the reconstructed interface geometry.
Other methods construct new connecting geometry through junction synthesis~\cite{yin2020coalesce}, customized connector design~\cite{koyama2015autoconnect}, or the insertion of parameterized connectors and functional structures~\cite{snap3d2026,zhao2026functionalization}, but are free to design the connection rather than conform to a fixed counterpart.
PhysPart~\cite{luo2025physpart} generates a missing part from the remaining object's point cloud under contact, collision, and motion constraints, but without image observations of the part.
In AmodalMate, the target part is partially observed in an image, and its hidden interface is repaired to fit a fixed mating part.

\subsection{Agentic 3D Modeling}
\label{sec:rel-agentic}

Language agents increasingly drive 3D modeling through tool use and executable programs.
They execute CAD operations~\cite{mallis2025cadassistant}, refine CAD code from visual feedback~\cite{alrashedy2025cadcodeverify}, and revise generated scenes with semantic and physical critics~\cite{sage2026}.
Procedura~\cite{lin2026procedura} verifies procedural assemblies through compilation and assembly-consistency checks, while GATOR~\cite{wu2026gator} edits objects reconstructed from images under observation-guided review.
Verified programs can further be stored in skill libraries for reuse~\cite{wang2023voyager,dynamicskills2026}.
TraceCAD~\cite{fan2026tracecad} localizes faulty modeling steps, repairs bounded dependency regions with geometry-preservation checks, and retains successful and failed repair outcomes for reuse.
AmodalMate applies agentic repair to hidden interfaces: a fixed mating part supplies geometric constraints absent from the image, and trial-assembly feedback guides local interface repair or correction of the upstream 2D completion and 3D generation stages.

\section{Method}
\label{sec:method}

\begin{figure*}[t]
\centering
\includegraphics[width=\textwidth]{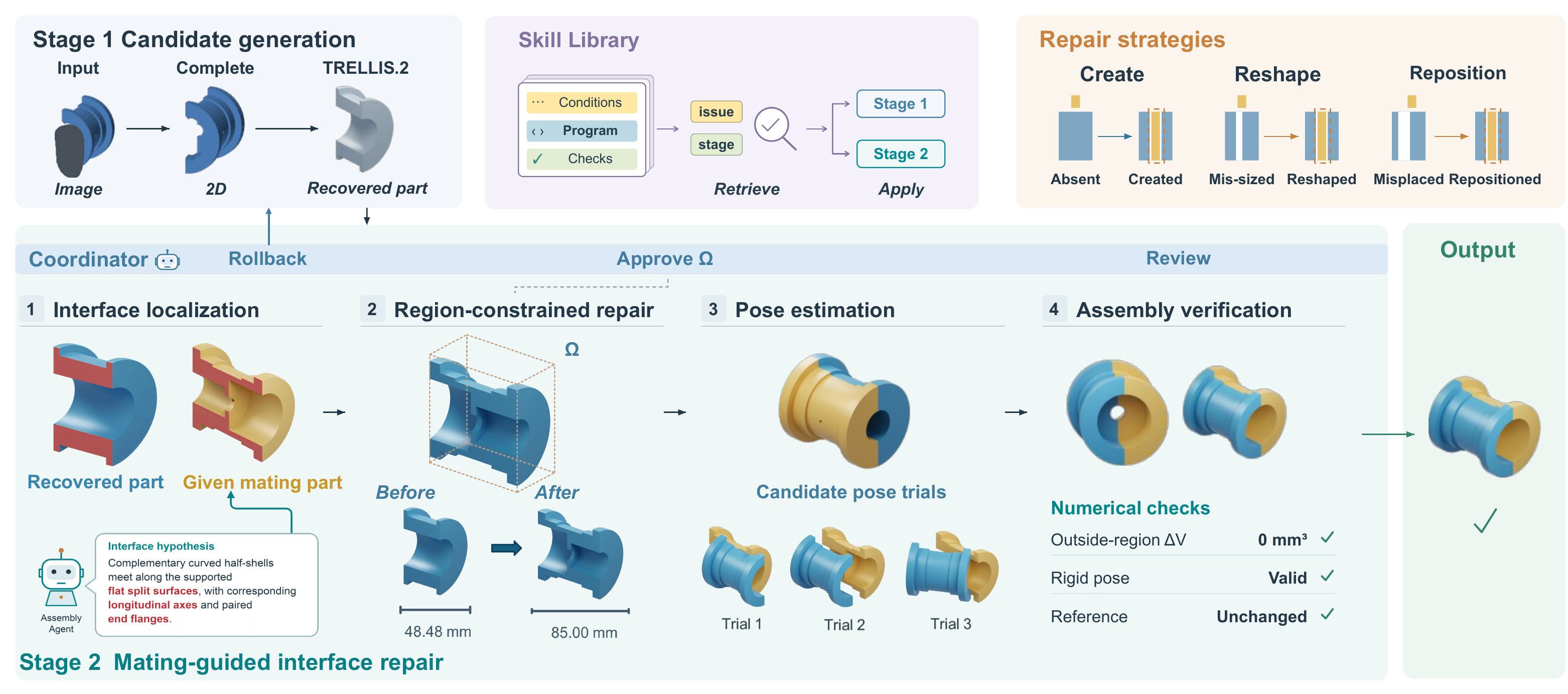}
\caption{\textbf{Overview of AmodalMate.}
\emph{Stage 1} (\cref{sec:candidate}): 2D amodal completion and image-to-3D generation lift the input image to a watertight candidate $\mathcal{A}$ (blue).
\emph{Stage 2} (\cref{sec:repair}): guided by the mating part $\mathcal{B}$ (gold), the assembly agent (1) proposes interface hypotheses, (2) repairs the interface within a coordinator-approved region $\Omega$, (3) estimates the pose, and (4) verifies the trial assembly.
The agent creates an absent feature, reshapes a mis-sized one, or repositions a misplaced one, while the coordinator rolls a malformed candidate back to Stage 1.
Agents retrieve verified repair programs from the skill library by issue and stage and adapt them to new parts (\cref{sec:skill}).}
\label{fig:pipeline}
\end{figure*}

\paragraph{Problem formulation.}
Let $I$ be a single calibrated image of a partially occluded target part, with visible-part mask $M_{\text{vis}}$ and occluder mask $M$, and let $\mathcal{B}$ be the fixed metric triangle mesh of its mating part in its own coordinate frame.
Our goal is to recover the complete metric solid $\mathcal{A}$ of the target part and a rigid assembly pose $T \in \mathrm{SE}(3)$ mapping $\mathcal{A}$ into the frame of $\mathcal{B}$ such that
(i) $\mathcal{A}$ agrees with the visible evidence in $I$ outside $M$ and
(ii) the placed part $T(\mathcal{A})$ forms a valid assembly with $\mathcal{B}$.

\paragraph{Overview.}
As shown in \cref{fig:pipeline}, AmodalMate organizes the pipeline into three stage-specialized agents overseen by a global \emph{coordinator}.
A \emph{completion agent} (2D) and a \emph{shape agent} (3D) first synthesize a regularized watertight candidate $\mathcal{A}$ constrained by the visible evidence via pretrained 2D amodal completion and image-to-3D models (\cref{sec:candidate}).
An \emph{assembly agent} then diagnoses and repairs the hidden interface against $\mathcal{B}$ within a coordinator-approved region $\Omega$ and estimates the assembly pose (\cref{sec:repair}).
The coordinator co-verifies trial assemblies and, when a defect originates upstream, rolls the pipeline back to the responsible stage agent to fix the error at its source.
All agents act through executable geometry programs checked by a deterministic executor and supported by a reusable skill library (\cref{sec:skill}).

\subsection{Candidate Generation}
\label{sec:candidate}

\paragraph{Initial 3D synthesis.}
Given $(I, M_{\text{vis}}, M)$, we perform 2D amodal completion following~\cite{fan2025multiagent}, which guides a pretrained inpainting model with fine-grained semantic descriptions of the occluded region.
The completion agent writes the inpainting prompt from the visible structure in $I$ and $M$ together with $\mathcal{B}$, using $\mathcal{B}$ solely for qualitative semantic guidance on the occluded structure.
The completed image is then lifted to a normalized 3D mesh $\bar{\mathcal{A}}$ by a pretrained image-to-3D model~\cite{xiang2025trellis2}.
After topological mesh cleanup, scale estimation recovers a uniform metric scale $s^{*} > 0$ by fitting the unoccluded silhouette of $s\bar{\mathcal{A}}$ to $M_{\text{vis}}$,
\begin{equation}
  s^{*} = \arg\min_{s > 0} \min_{V} \; \mathcal{L}_{\text{sil}}\!\big(\Pi_{V}(s\bar{\mathcal{A}}) \setminus M,\; M_{\text{vis}}\big),
  \label{eq:scale}
\end{equation}
where $\Pi_{V}$ denotes calibrated silhouette projection from view $V$ and $\mathcal{L}_{\text{sil}}$ measures silhouette mismatch; shape-preserving solidification then converts $s^{*}\bar{\mathcal{A}}$ into a watertight solid for Boolean operations.

\paragraph{Primitive-level regularization.}
Generative models often distort basic mechanical primitives (\eg, wavy straight edges or bumpy planar faces), hindering downstream interface measurement.
Before considering assembly with $\mathcal{B}$, the completion and shape agents perform single-part self-regularization strictly on geometry supported by the visible evidence, without fitting to $\mathcal{B}$.
When visual inspection flags such defects, the completion agent refines the 2D completion by fitting constrained polygons or ellipses anchored to visible edges (\eg, enforcing parallel lines, symmetry, or circular ends), and after lifting to 3D, the shape agent corrects distorted planar or cylindrical faces and removes spurious attached layers with bounded mesh edits.
Each edit is written as a program, checked by the deterministic executor, and accepted only after single-part visual re-inspection, yielding the initial candidate $\mathcal{A}$.

\subsection{Mating-Guided Interface Repair}
\label{sec:repair}

Since qualitative prompting and single-part regularization do not enforce metric compatibility with $\mathcal{B}$, AmodalMate recovers the hidden interface through a closed loop of interface localization, region-constrained repair, pose estimation, and verification.

\paragraph{Interface localization.}
To localize where $\mathcal{A}$ engages $\mathcal{B}$, the assembly agent proposes interface hypotheses by matching mating features on $\mathcal{B}$ against regions of $\mathcal{A}$ indicated by the visible structure in $I$, the occluded zone $M$, and 3D shape cues.
When correspondence is ambiguous, it scores these hypotheses from joint geometric and visual evidence, pursuing the top-ranked hypothesis while retaining the rest as fallbacks.
On the active hypothesis, the agent runs case-specific measurement programs (\eg, axial bore probing or cross-sectional slicing) to compare $\mathcal{A}$ metrically against $\mathcal{B}$.
Compatible candidates skip to pose estimation, whereas blocking discrepancies are diagnosed as \emph{absent} (missing opening or seat), \emph{mis-sized or misplaced} (mismatched diameter, width, or offset), or \emph{malformed} (structurally invalid surrounding geometry, \eg, a multi-shell bore wall).

\paragraph{Region-constrained repair.}
To protect visible geometry, local interface edits are confined to a coordinator-approved bounding region $\Omega \subset \mathbb{R}^3$ proposed by the assembly agent.
Within $\Omega$, an \emph{absent} feature is \emph{created} at a structurally consistent pose (\eg, along a plate centerline or existing hole row) using metric dimensions $\theta(\mathcal{B})$ measured on $\mathcal{B}$.
A \emph{mis-sized} feature is \emph{reshaped} by adding or removing material to match $\theta(\mathcal{B})$ while retaining its visibly supported axis and position, and a \emph{misplaced} feature is \emph{repositioned} by filling it and recreating it at the offset measured on $\mathcal{B}$.
The assembly agent writes an edit program $\mathcal{F}_{\text{edit}}$ (typically Boolean union or difference with primitives parameterized by $\theta(\mathcal{B})$, \eg, a cylinder sized to the mating shaft),
\begin{equation}
  \mathcal{A}' = \mathcal{F}_{\text{edit}}\!\big(\mathcal{A},\, \Omega;\, \theta(\mathcal{B})\big)
  \quad \text{s.t.} \quad
  \mathcal{A}' \setminus \Omega = \mathcal{A} \setminus \Omega,
  \label{eq:repair}
\end{equation}
and the deterministic executor independently re-runs $\mathcal{F}_{\text{edit}}$ to enforce \cref{eq:repair}, closed-mesh validity of $\mathcal{A}'$, and invariance of $\mathcal{B}$ and $s^{*}$.

\paragraph{Pose estimation.}
Given the repaired solid $\mathcal{A}'$ (or $\mathcal{A}$ when unedited), the assembly agent writes a pose-estimation program to compute the rigid transform $T \in \mathrm{SE}(3)$ placing the part against $\mathcal{B}$:
\begin{equation}
  T = T_{\text{align}}(f_{\mathcal{A}'}, f_{\mathcal{B}}) \circ G,
  \qquad G \in \mathcal{G}_{\text{free}} \subseteq \mathrm{SE}(3),
  \label{eq:pose}
\end{equation}
where $T_{\text{align}}$ aligns the matched mating features $(f_{\mathcal{A}'}, f_{\mathcal{B}})$ and the program resolves $G$ within the remaining unconstrained subgroup $\mathcal{G}_{\text{free}}$ (\eg, rotation about a bore axis) to form a trial assembly $T(\mathcal{A}')$ with $\mathcal{B}$.

\paragraph{Assembly verification.}
Each trial assembly undergoes both programmatic checks and dual-agent visual review.
The executor first verifies mesh validity, rigid-transform validity of $T$, and consistency with the pre-assembly candidate and unmodified $\mathcal{B}$.
The assembly agent and coordinator then independently inspect rendered global and close-up interface views for proper seating, unobstructed engagement, and preserved visible geometry.
Acceptance requires passing the programmatic checks and both agents finding no visual defect, updating $\mathcal{A} \leftarrow \mathcal{A}'$.
Occluded or inconclusive views trigger additional diagnostic renders before any pass decision.
When verification fails or initial diagnosis flags a \emph{malformed} candidate, recovery routes by cause within bounded local and upstream budgets: local discrepancies revisit pose estimation, fallback interface hypotheses, or $\Omega$-repairs, whereas upstream structural defects trigger a coordinator-led \emph{rollback} to the source stage (refining 2D prompt constraints if the main body contradicts $\mathcal{B}$, or separating duplicated shells in 3D regularization) before rerunning downstream stages.

\subsection{Skill Library}
\label{sec:skill}

Because structural and interface defects recur across parts~\cite{fan2026tracecad}, AmodalMate distills solved repairs into a reusable skill library~\cite{wang2023voyager,dynamicskills2026} to avoid repeating diagnosis and program synthesis from scratch.

\paragraph{Skill distillation.}
From repairs resolved via \cref{sec:repair}, the library scopes each skill to its stage agent (\emph{completion}, \emph{shape}, or \emph{assembly}), bounding retrieval while preventing cross-stage edits.
Verified repairs are abstracted by their producing agent into entries recording the procedure, applicability preconditions, exclusion rules, and, where executable, a parameterized program.
Failed attempts become negative entries storing misleading symptoms to avoid repeating unsuccessful routes without new evidence.
Alias rules map symptoms and tags onto canonical issue codes, grouping duplicates while preserving verification records.

\paragraph{Adaptive reuse.}
For each defect, symptom descriptions are normalized to canonical issue codes (\eg, unifying internal and duplicated shells) to query an inverted index over codes and tags.
After filtering out other stages and triggered exclusion rules, remaining candidates are ranked for the agent to inspect full preconditions and judge applicability on the current geometry.
Since dimensions and placement vary across parts, the agent rebinds a retrieved program's parameters to $\theta(\mathcal{B})$ and the edit locus on $\mathcal{A}$, adapting program logic when needed.
Adapted repairs undergo the executor checks (\cref{eq:repair}) and verification of \cref{sec:repair}, catching skills retrieved from misleading symptoms.

\begin{figure*}[t]
\centering
\includegraphics[width=\textwidth]{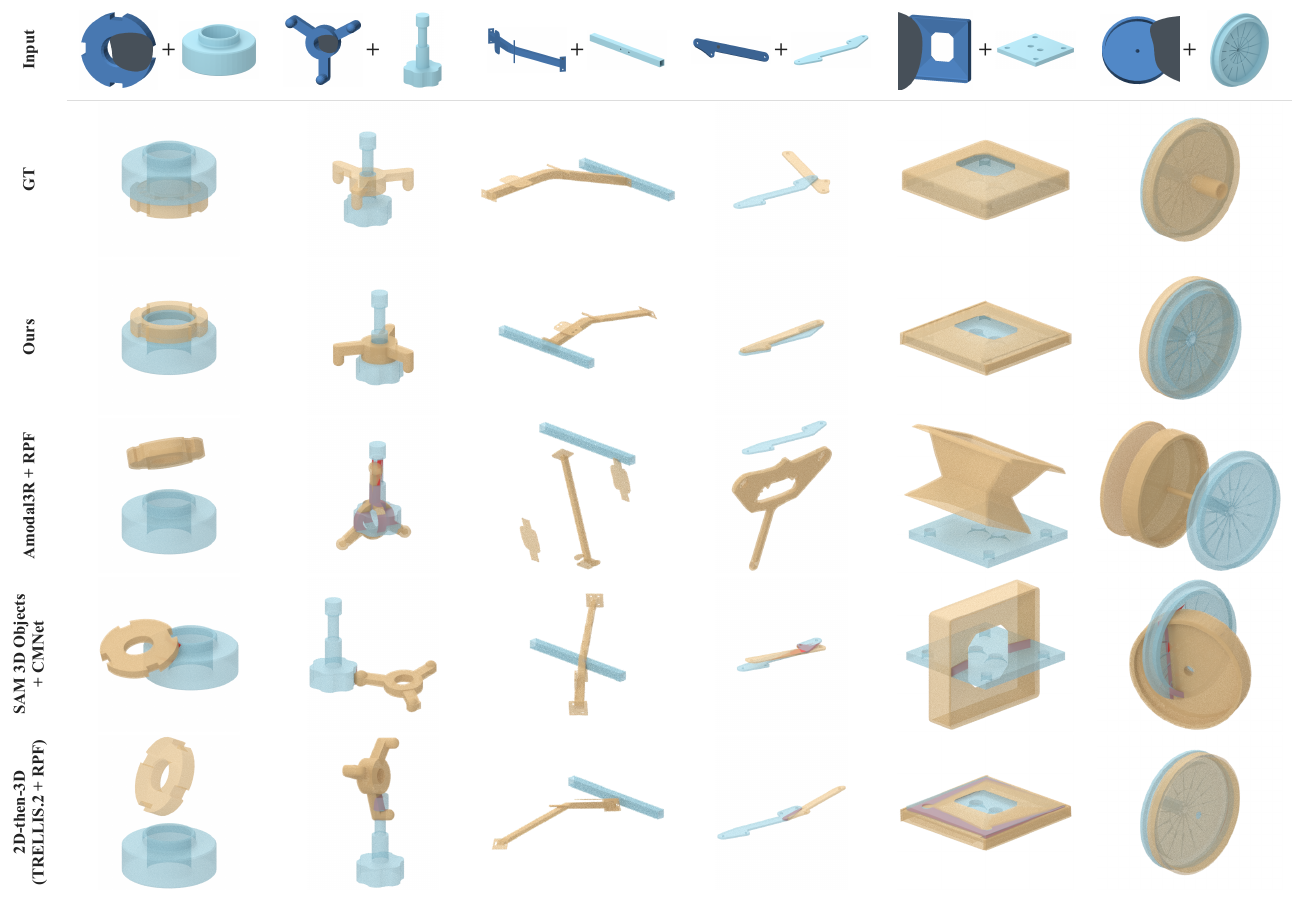}
\caption{\textbf{Qualitative comparison} on six benchmark pairs. \emph{Input} shows the occluded target part (dark blue, occluder in gray) and mating part $\mathcal{B}$ (light blue); lower rows show ground truth (GT) and predicted assemblies of $\mathcal{A}$ (tan) with $\mathcal{B}$ (interpenetration in red). Baselines float off or penetrate $\mathcal{B}$, whereas AmodalMate (Ours) seats cleanly. Remaining generator--assembler pairs are in the supplement.}
\label{fig:qualitative}
\end{figure*}

\section{Experiments}
\label{sec:exp}

\subsection{Benchmark}
\label{sec:benchmark}

\paragraph{Dataset construction.}
From the official test splits of the Fusion 360 Gallery Assembly Dataset~\cite{willis2022joinable}, we curate 100 CAD part pairs with watertight, non-interpenetrating ground-truth assemblies and render them synthetically.
The benchmark spans diverse mechanical joints, including planar mounts, cavity inserts, non-circular sockets, grooves, corner seats, and shaft--hole fits.

\paragraph{Interface-centric occlusion.}
Rather than occluding arbitrary object regions, which may leave the joint fully exposed, we place occlusion over the \emph{mating interface}.
From views showing both the part body and the interface, we apply a single connected occluder that covers the interface partially to completely without tracing its contour (curation and occlusion details are in the supplement).

\subsection{Evaluation Protocol}
\label{sec:protocol}

We report \emph{reconstruction quality} and \emph{assembly quality} as separate column groups in \cref{tab:main}, since plausible shapes may fail to fit while edited parts that fit could distort visible geometry.
All metrics are computed in millimeters on raw output meshes without post-processing (no hole filling, smoothing, simplification, or component removal), using $10^5$ area-uniform surface points (fixed seed) against full triangle surfaces and normalizing distances by the ground-truth target bounding-box diagonal $L$.

\paragraph{Reconstruction quality.}
To evaluate shape independently of predicted placement, we undo each output's assembly transform and align $\mathcal{A}$ to ground-truth $\mathcal{A}^{*}$ via rigid ICP (best of identity plus 24 proper PCA initializations by symmetric surface distance).
\textbf{CD-R} is the $L$-normalized symmetric mean Chamfer distance ($\times 10^{3}$); \textbf{F-R} is the surface F-score at $0.01L$; \textbf{IoU} is volumetric intersection over union; and \textbf{NC} is symmetrized nearest-point normal consistency.

\paragraph{Assembly quality.}
Evaluated directly at the predicted pose $T(\mathcal{A})$ alongside $\mathcal{B}$ without alignment, \textbf{CD-A} and \textbf{F-A} match CD-R and F-R against the assembled $\mathcal{A}^{*}$, capturing joint shape and pose error.
\textbf{Acc} (\%) is human-judged assembly accuracy on anonymized predictions shown identically across three paired viewpoints (with optional interactive transparency and section cuts): success requires engaging the ground-truth interface at the correct position and orientation, proper seating, and no fit-defeating interference (accepting exact symmetries; unresolved cases count as failures).
Volumes are estimated via the generalized winding number~\cite{barill2018fast} to handle open meshes.
\textbf{IVR} (\%) is the mean intersection volume ratio of $T(\mathcal{A})$ and $\mathcal{B}$ relative to their summed volume, and \textbf{IPR} (\%) is the interpenetration rate: the percentage of pairs whose non-contact overlap exceeds $0.01\%$ of the smaller part's volume.
Acc and IPR are evaluated over all benchmark pairs, whereas continuous mesh metrics are averaged over the shared subset of completed runs across all methods.

\subsection{Experimental Setup}
\label{sec:baselines}

\paragraph{Baselines.}
We evaluate four combinations of direct-3D reconstruction and assembly models, plus two 2D-then-3D controls without mating-guided repair.
For reconstruction, \textbf{Amodal3R}~\cite{wu2025amodal3r} completes occluded geometry from the image and masks, while \textbf{SAM 3D Objects}~\cite{sam3dteam2025sam3d} reconstructs from the image and object mask.
Each is paired with \textbf{Rectified Point Flow (RPF)}~\cite{sun2025rpf} and \textbf{CMNet}~\cite{lee2025combinative}, which predict poses from point clouds sampled while preserving relative part scale and de-normalized against $\mathcal{B}$.
\textbf{2D-then-3D} completes the occluded part in 2D with Fan~\etal~\cite{fan2025multiagent}, lifts it to 3D with TRELLIS.2~\cite{xiang2025trellis2}, and poses it with RPF or CMNet, without mating-guided repair.

\paragraph{Implementation.}
AmodalMate uses frozen Fan~\etal~\cite{fan2025multiagent} for 2D completion, frozen TRELLIS.2~\cite{xiang2025trellis2} for image-to-3D, and GPT-6 Astra as the agent backbone, with fixed seeds and per-case request, token, and retry budgets.
The skill library (\cref{sec:skill}) is distilled on 50 disjoint development pairs and frozen before evaluation.
Baseline configurations and inference costs are detailed in the supplement.

\subsection{Main Results}
\label{sec:main-results}

\begin{table*}[t]
\centering
\caption{\textbf{Main comparison} of reconstruction and assembly quality on our benchmark.}
\label{tab:main}
\small
\setlength{\tabcolsep}{3pt}
\renewcommand{\arraystretch}{1.15}
\begin{tabular*}{\textwidth}{@{\extracolsep{\fill}}lccccccccc@{}}
\toprule
\multirow{2}{*}{Method}
  & \multicolumn{4}{c}{Reconstruction Quality}
  & \multicolumn{5}{c}{Assembly Quality} \\
\cmidrule(lr){2-5} \cmidrule(l){6-10}
  & CD-R $\downarrow$ & F-R $\uparrow$ & IoU $\uparrow$ & NC $\uparrow$
  & CD-A $\downarrow$ & F-A $\uparrow$ & Acc (\%) $\uparrow$ & IVR (\%) $\downarrow$ & IPR (\%) $\downarrow$ \\
\midrule
Amodal3R + RPF                  & 32.74 & 0.3900 & 0.0992 & 0.7139 & 574.41 & 0.0309 & 1.00  & 0.6449 & 57.00 \\
SAM 3D Objects + RPF            & 32.13 & 0.4993 & 0.1299 & 0.7713 & 638.27 & 0.0237 & 5.00  & 0.7587 & 54.00 \\
Amodal3R + CMNet                & 32.74 & 0.3900 & 0.0992 & 0.7139 & 424.92 & 0.0413 & 2.00  & 1.4181 & 97.00 \\
SAM 3D Objects + CMNet          & 32.13 & 0.4993 & 0.1299 & 0.7713 & 399.62 & 0.0582 & 4.00  & 1.5708 & 98.00 \\
2D-then-3D (TRELLIS.2 + RPF)      & 22.82 & 0.5531 & 0.4340 & 0.7845 & 625.34 & 0.0638 & 12.00 & 2.7773 & 59.00 \\
2D-then-3D (TRELLIS.2 + CMNet)    & 22.82 & 0.5531 & 0.4340 & 0.7845 & 580.49 & 0.0325 & 1.00  & 4.5926 & 77.00 \\
\midrule
\textbf{AmodalMate (ours)}
  & \textbf{17.84} & \textbf{0.5664} & \textbf{0.4628} & \textbf{0.7896}
  & \textbf{236.61} & \textbf{0.2516} & \textbf{59.00} & \textbf{0.0025} & \textbf{3.00} \\
\bottomrule
\end{tabular*}
\end{table*}

\begin{figure*}[t]
\centering
\includegraphics[width=\textwidth]{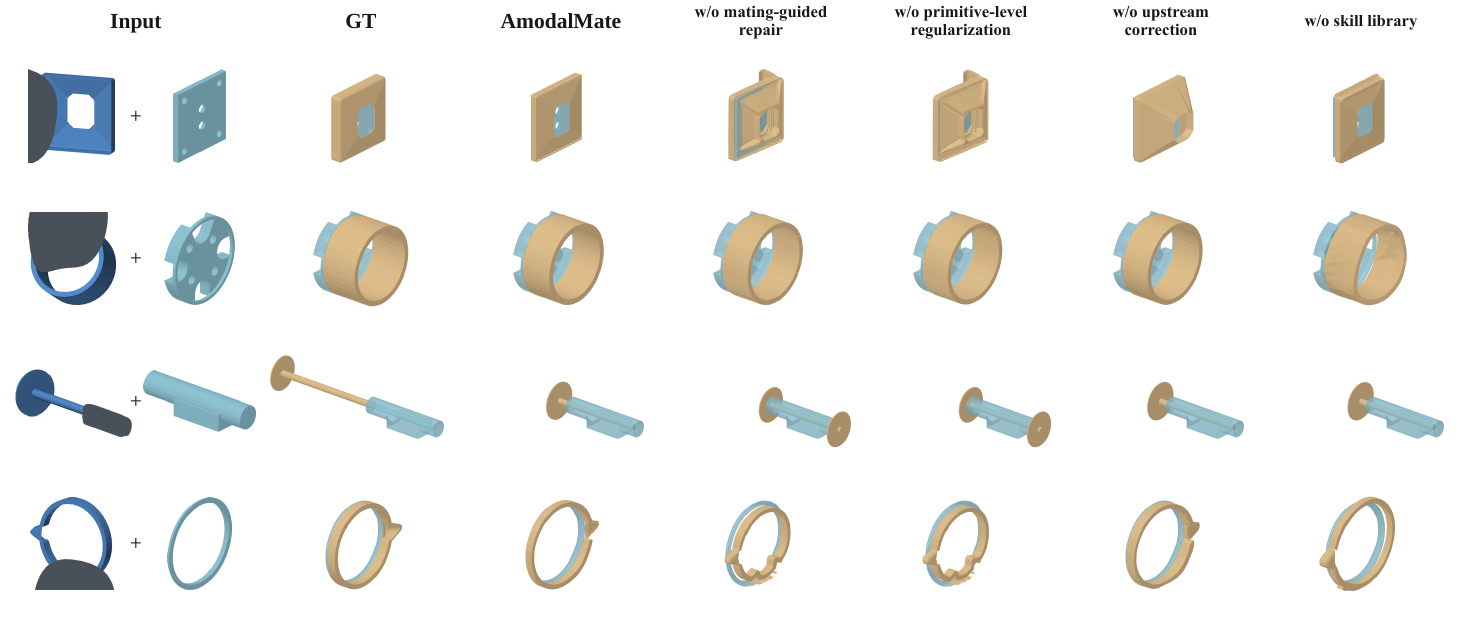}
\caption{\textbf{Qualitative ablation} on four benchmark pairs across ground truth (GT), full AmodalMate, and the ablated variants in \cref{tab:ablation} (colors as in \cref{fig:qualitative}). Removing any component degrades interface geometry or final seating on $\mathcal{B}$.}
\label{fig:ablation}
\end{figure*}

\paragraph{Quantitative comparison.}
In \cref{tab:main}, all direct-3D baselines fail at assembly ($\text{Acc} \le 5\%$, $\text{IPR}$ 54\%--98\%).
Upgrading only the generator (SAM 3D Objects vs.\ Amodal3R) improves reconstruction (notably F-R and IoU) but not assembly, whereas swapping the assembler (CMNet vs.\ RPF) improves CD-A and F-A only by forcing mismatched meshes into $\mathcal{B}$, doubling IVR and pushing IPR to 97\%--98\%.
Better pose estimation cannot salvage incompatible interfaces.
2D-then-3D cuts CD-R to 22.82 and raises IoU to 0.4340, yet still fails at assembly ($\text{Acc} \le 12\%$, IPR 59\%--77\%).
A better completion alone does not yield a part that fits $\mathcal{B}$.
AmodalMate outperforms all baselines on every metric, reaching 59\% Acc (vs.\ at most 12\%) and nearly eliminating interpenetration (3\% IPR, 0.0025\% IVR).
It also achieves the best reconstruction (CD-R 17.84, IoU 0.4628), reduces CD-A by 41\% over the best baseline, and remains consistent even under full interface occlusion (per-level breakdown in the supplement).

\begin{table*}[t]
\centering
\caption{\textbf{Ablation study} on the first 30 benchmark pairs under identical per-case budgets.}
\label{tab:ablation}
\small
\setlength{\tabcolsep}{3pt}
\renewcommand{\arraystretch}{1.15}
\begin{tabular*}{\textwidth}{@{\extracolsep{\fill}}lccccccccc@{}}
\toprule
\multirow{2}{*}{Setting}
  & \multicolumn{4}{c}{Reconstruction Quality}
  & \multicolumn{5}{c}{Assembly Quality} \\
\cmidrule(lr){2-5} \cmidrule(l){6-10}
  & CD-R $\downarrow$ & F-R $\uparrow$ & IoU $\uparrow$ & NC $\uparrow$
  & CD-A $\downarrow$ & F-A $\uparrow$ & Acc (\%) $\uparrow$ & IVR (\%) $\downarrow$ & IPR (\%) $\downarrow$ \\
\midrule
w/o mating-guided repair            & 31.42 & 0.3919 & 0.3172 & 0.6778 & 276.65 & 0.1535 & 43.33 & 0.5916 & 40.00 \\
w/o primitive-level regularization  & 35.10 & 0.3911 & 0.3114 & 0.6775 & 207.88 & 0.1957 & 46.67 & 0.4096 & 40.00 \\
w/o upstream correction             & 16.81 & 0.5557 & 0.3976 & 0.7941 & 294.40 & \textbf{0.2858} & 43.33 & 0.0055 & \textbf{3.33} \\
w/o skill library                   & 27.86 & 0.5068 & 0.3951 & 0.7583 & 235.04 & 0.2299 & 53.33 & 0.0067 & 6.67 \\
\midrule
\textbf{AmodalMate (full)}
  & \textbf{12.30} & \textbf{0.6211} & \textbf{0.5167} & \textbf{0.8497}
  & \textbf{184.15} & 0.2752 & \textbf{66.67} & \textbf{0.0010} & 6.67 \\
\bottomrule
\end{tabular*}
\end{table*}

\paragraph{Qualitative comparison.}
In \cref{fig:qualitative}, Amodal3R fragments thin parts (column 3) or distorts them into warped shells (columns 4--5), while RPF leaves them floating off $\mathcal{B}$ (columns 1, 6).
SAM 3D Objects yields cleaner shapes, yet CMNet forces them through $\mathcal{B}$ (\eg, columns 3, 5), reflecting its 97\%--98\% IPR.
2D-then-3D better preserves global shape, but its parts still float off (column 1) or penetrate $\mathcal{B}$ at the interface (columns 2, 4, 5).
AmodalMate recovers connected parts that seat cleanly on $\mathcal{B}$ without visible interpenetration; where single-part inputs leave the mating side or joint pose ambiguous (columns 1, 3, 4), non-ground-truth placements incur CD-A error and, beyond exact symmetries, count as Acc failures.

\subsection{Ablation Study}
\label{sec:ablation}

\paragraph{Component ablations.}
Under identical budgets on the 30-pair subset (\cref{tab:ablation}), we ablate four variants:
\textbf{w/o mating-guided repair} disables local edits and rollbacks (\cref{sec:repair}) while keeping regularized candidates and programmatic pose estimation;
\textbf{w/o primitive-level regularization} skips 2D/3D primitive refinement (\cref{sec:candidate}) while keeping cleanup, scale estimation, and solidification;
\textbf{w/o upstream correction} retains $\Omega$-edits without rolling malformed candidates back to Stage 1; and
\textbf{w/o skill library} disables skill retrieval (\cref{sec:skill}) so programs are synthesized from scratch.
In \cref{tab:ablation}, removing any component drops Acc from 66.67\% to 43.33\%--53.33\% and degrades reconstruction (12.30 vs.\ 16.81--35.10 CD-R; 0.5167 vs.\ 0.3114--0.3976 IoU).
Disabling repair or regularization raises IPR sixfold to 40.00\%, whereas forbidding rollbacks keeps overlap low (3.33\% IPR, 0.0055\% IVR) via $\Omega$-edits yet yields the worst CD-A (294.40) and 43.33\% Acc as local edits cannot fix upstream defects.
Visually (\cref{fig:ablation}), omitting repair or regularization leaves malformed cavities (row 1), a spurious shaft flange (row 3), or a jagged arc (row 4); forbidding rollbacks leaves a collapsed frame (row 1); and omitting the skill library yields uneven sleeve walls (row 2) and an off-axis split ring (row 4).

\begin{figure}[t]
\centering
\includegraphics[width=\columnwidth]{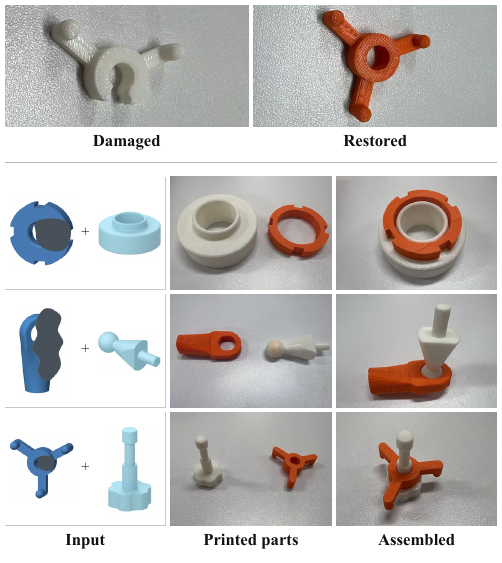}
\caption{\textbf{Applications.} \emph{Top}: damaged part restoration, replacing a fractured part (white) with a restored 3D print (orange). \emph{Bottom}: physical fabrication from occluded inputs, showing printed parts ($\mathcal{A}$ in orange, $\mathcal{B}$ in white) and their assemblies.}
\label{fig:applications}
\end{figure}

\subsection{More Applications}
\label{sec:applications}

\paragraph{Damaged part restoration.}
AmodalMate applies directly to fractured parts by treating the surviving fragment as $M_{\text{vis}}$ and masking the broken region as $M$ (\cref{fig:applications}, top).
Guided by the intact counterpart $\mathcal{B}$, it reconstructs both the missing structure and a compatible joint while preserving the undamaged body.

\paragraph{Physical fabrication.}
Because AmodalMate outputs watertight solids, its predictions slice for 3D printing without manual mesh fixing.
When 3D-printed (\cref{fig:applications}, bottom), unrepaired candidates jam or wobble at the joint, whereas repaired parts insert smoothly into $\mathcal{B}$ and seat flush.

\section{Conclusion}
\label{sec:conclusion}

We introduced \emph{amodal 3D completion for assembly}, recovering an occluded mechanical part from a single image to match visible evidence and fit a given 3D counterpart.
AmodalMate pairs regularized candidate synthesis with closed-loop mating-guided repair, using programmatic diagnosis and trial assembly to guide bounded local edits or upstream rollbacks while distilling verified repairs into a reusable skill library.
Across our interface-centric occlusion benchmark, it substantially improves reconstruction and assembly accuracy with near-zero interpenetration, even under full interface occlusion, and enables physical fabrication and damaged-part restoration.

\paragraph{Limitations and future work.}
Our current formulation assumes given masks, synthetic benchmark evaluation, and pairwise rigid fits against a complete counterpart.
Extending mating-guided completion to in-the-wild scenes with joint perception and to multi-part, articulated, or compliant assemblies is a promising direction for future work.

{
    \small
    \bibliographystyle{ieeenat_fullname}
    \bibliography{main}
}

\clearpage
\ifdefined\isArxivVersion\else
\setcounter{page}{1}
\ifdefined\theHpage\renewcommand{\theHpage}{supp.\arabic{page}}\fi
\fi
\maketitlesupplementary
\begingroup
\appendix
\renewcommand{\thefigure}{\arabic{figure}}
\renewcommand{\thetable}{\arabic{table}}

\section{Evaluation Details}

\noindent\textbf{Dataset selection.} The Fusion 360 Gallery Assembly Dataset used by JoinABLe~\cite{willis2022joinable} represents parts as boundary representations (B-Reps) and triangle meshes, where each joint set specifies pairwise placement and joint motion. From its official \texttt{test} and \texttt{mix\_test} splits, we curate 100 pairs (48 \texttt{test}, 52 \texttt{mix\_test}) after screening out non-watertight meshes and ground-truth assemblies with pre-existing overlap, comprising 67 rigid, 21 revolute, 8 slider, 3 cylindrical, and 1 planar joint.

\begin{figure}[t]
\centering
\includegraphics[width=\columnwidth]{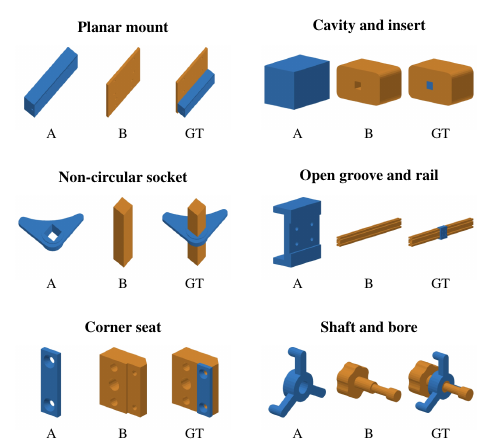}
\caption{\textbf{Representative mating interfaces.} Each triplet shows target $\mathcal{A}$, mate $\mathcal{B}$, and their ground-truth assembly.}
\label{amsupp:fig1}
\end{figure}

\noindent\textbf{Mating interfaces.} For interface repair, we group the pairs by the geometry of the mating surfaces (\cref{amsupp:fig1}): 57 planar mounts, 10 cavity inserts, 8 non-circular sockets, 3 open grooves, 3 corner seats, and 2 shaft--hole fits. The remaining 17 pairs are unassigned.

\begin{figure}[t]
\centering
\includegraphics[width=\columnwidth]{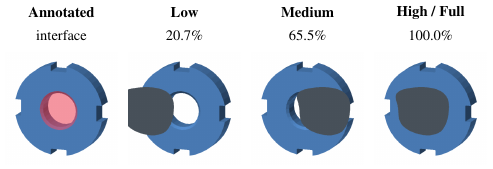}
\caption{\textbf{Interface coverage at a fixed viewpoint.} A single test pair is shown under Low, Medium, and Full occlusion. Pink marks the interface; gray marks the occluder.}
\label{amsupp:fig2}
\end{figure}

\begin{figure*}[t]
\centering
\includegraphics[width=\textwidth]{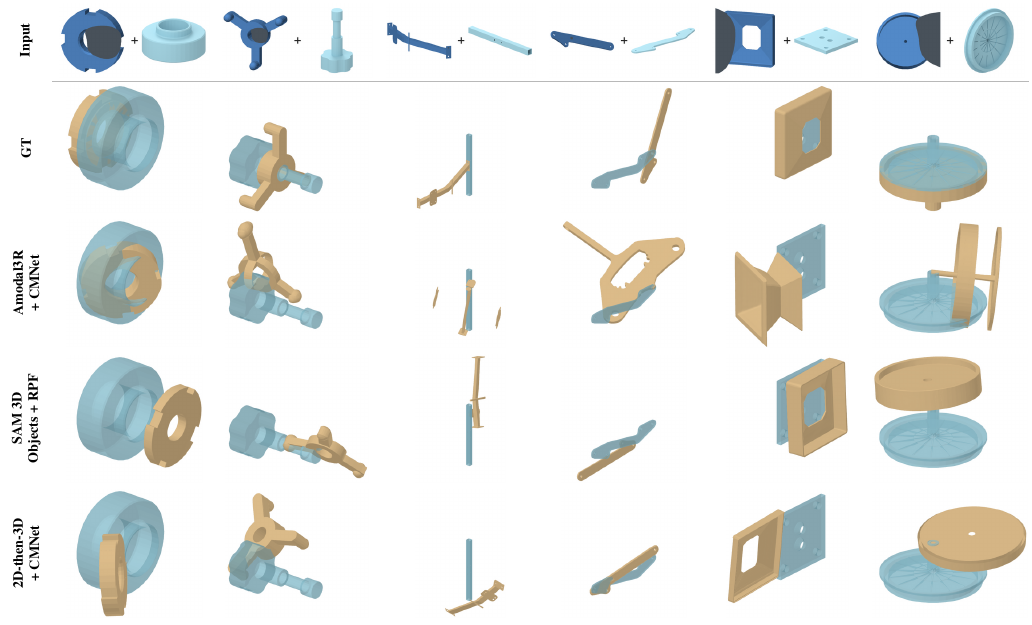}
\caption{\textbf{Additional baseline assemblies for the six inputs in \cref{fig:qualitative}.} GT and predictions share a camera and scale within each column (target in tan, mate in blue).}
\label{amsupp:fig5}
\end{figure*}

\noindent\textbf{Interface occlusion.} As in \cref{sec:method} of the main paper, $I$ denotes the input image, $M_{\mathrm{vis}}$ the visible-part mask, and $M$ the occluder mask. For each pair, we select a view that exposes both the target body and its mating interface and project the annotated mating surfaces to obtain the interface region $J$. Measuring interface coverage as $|M\cap J|/|J|$, we partition the benchmark into Low (20\%, 40 pairs), Medium (65\%, 40 pairs), and Full (100\%, 20 pairs) occlusion levels while keeping the target body partially visible, fitting one connected occluder over $J$ without tracing its contour (\cref{amsupp:fig2}).

\begin{table*}[t]
\centering
\caption{\textbf{Assembly performance by interface coverage.} Acc and IPR are percentages of the assigned pairs in each group. CD-A is reported for evaluated meshes in units of $10^{-3}$.}
\label{amsupp:tab1}
{\small\setlength{\tabcolsep}{2pt}\begin{tabular*}{\textwidth}{@{\extracolsep{\fill}}l*{9}{r}@{}}\toprule &\multicolumn{3}{c}{Low ($n=40$)}&\multicolumn{3}{c}{Medium ($n=40$)}&\multicolumn{3}{c}{High / Full ($n=20$)}\\\cmidrule(lr){2-4}\cmidrule(lr){5-7}\cmidrule(l){8-10}Method &Acc (\%)$\uparrow$&CD-A$\downarrow$&IPR$\downarrow$&Acc (\%)$\uparrow$&CD-A$\downarrow$&IPR$\downarrow$&Acc (\%)$\uparrow$&CD-A$\downarrow$&IPR$\downarrow$\\\midrule
Amodal3R + RPF & 0.0 & 368.31 & 50 & 2.5 & 727.00 & 62.5 & 0.0 & 623.13 & 60 \\
SAM 3D + RPF & 7.5 & 474.34 & 45 & 5.0 & 767.58 & 55 & 0.0 & 658.86 & 70 \\
Amodal3R + CMNet & 2.5 & 262.27 & 92.5 & 2.5 & 555.28 & 100 & 0.0 & 440.65 & 100 \\
SAM 3D + CMNet & 2.5 & 313.31 & 95 & 0.0 & 505.00 & 100 & 15.0 & 325.21 & 100 \\
2D-then-3D + RPF & 15.0 & 491.42 & 60 & 10.0 & 843.25 & 47.5 & 10.0 & 552.69 & 80 \\
2D-then-3D + CMNet & 0.0 & 295.81 & 80 & 0.0 & 1077.89 & 65 & 5.0 & 379.27 & 95 \\
\midrule
\textbf{AmodalMate} & \textbf{52.5} & \textbf{109.07} & \textbf{0} & \textbf{67.5} & \textbf{305.75} & \textbf{7.5} & \textbf{55.0} & \textbf{324.55} & \textbf{0} \\
\bottomrule\end{tabular*}}
\end{table*}

\noindent\textbf{Results by occlusion level.} \Cref{amsupp:tab1} breaks down Acc, CD-A, and IPR across the three occlusion groups: baselines remain at or below 15\% Acc with severe interpenetration across all levels, whereas AmodalMate maintains high accuracy and near-zero IPR even under Full (100\%) interface occlusion.

\section{Experimental Setup}

\noindent\textbf{AmodalMate inference.} All four agents use GPT-6 Astra with medium reasoning effort and an output limit of 8,192 tokens per request. Rather than fixing a turn count, we give the agents a shared budget of 150 requests per case and check a threshold of 7 million reported tokens between actions. Generation starts from seed 42. The controller allows at most three upstream recoveries per run, at most two for the same issue, and at most one return to 2D completion.

\begin{table*}[t]
\centering
\caption{\textbf{Six generator--assembler combinations.} The reconstruction in the first column is held fixed across each row.}
\label{amsupp:tab2}
{\small\begin{tabular*}{\textwidth}{@{\extracolsep{\fill}}p{.49\textwidth}ll@{}}\toprule Generator and input & RPF pose & CMNet pose\\\midrule Amodal3R: occluded RGB and three-valued mask & Amodal3R + RPF & Amodal3R + CMNet\\[2pt] SAM 3D Objects: RGB and visible-target mask & SAM 3D Objects + RPF & SAM 3D Objects + CMNet\\[2pt] 2D-then-3D: 2D completion, then TRELLIS.2 & TRELLIS.2 + RPF & TRELLIS.2 + CMNet\\\bottomrule\end{tabular*}}
\end{table*}

\noindent\textbf{Baseline configurations.} Each row of \cref{amsupp:tab2} generates one metric reconstruction of $\mathcal{A}$. RPF~\cite{sun2025rpf} and CMNet~\cite{lee2025combinative} take that same shape and $\mathcal{B}$ and independently predict a rigid assembly pose. Neither repairs the resulting mating interface. Uniform scale is calibrated against the visible silhouette; the camera-fit pose is not reused as the assembly pose.

\noindent\textbf{Shape generation.} Synthetic masks encode visible $\mathcal{A}$, occluder and background for Amodal3R~\cite{wu2025amodal3r}, but only visible $\mathcal{A}$ for SAM 3D Objects~\cite{sam3dteam2025sam3d}. Amodal3R uses 12 structure and 12 latent steps (guidance 7.5/3; mask dilation kernel 3). SAM 3D Objects uses 25 structure and 25 latent steps (guidance 7/1; FP16). The 2D-then-3D route completes the occluded image~\cite{fan2025multiagent} before frozen TRELLIS.2~\cite{xiang2025trellis2} lifts it with a $512\!\rightarrow\!1024$ cascade (seed 42).

\noindent\textbf{Pose estimation.} Rectified Point Flow (RPF) estimates poses from learned point-wise flow toward an assembled configuration (one generation, 50 Euler steps). CMNet instead matches complementary surface regions using its pretrained everyday-assembly checkpoint. Both pose estimators use seed 42 and return $\mathcal{A}$ in the fixed frame of $\mathcal{B}$.

\noindent\textbf{Additional baselines.} \Cref{amsupp:fig5} shows the remaining baselines on the six inputs from \cref{fig:qualitative} of the main paper. Both CMNet combinations shown here produce interpenetration on all six inputs. SAM 3D Objects + RPF avoids detected interpenetration in three of the six, yet none of its six assemblies is judged correct: avoiding overlap alone does not ensure that the target seats at the intended interface.

\section{Additional Experimental Results}

\begin{table}[htbp]
\centering
\caption{\textbf{Mean cost per assigned case.} Each mean includes all 30 cases assigned to that setting (12 Low, 12 Medium, 6 Full), including runs that stopped early.}
\label{amsupp:tab4}
{\small\setlength{\tabcolsep}{1.4pt}\renewcommand{\arraystretch}{1.10}\begin{tabular*}{\columnwidth}{@{}l@{\extracolsep{\fill}}rr@{}}\toprule
Setting & \shortstack[r]{Time\\(min/case)} & \shortstack[r]{Reported tokens\\(M/case)}\\\midrule
AmodalMate (full) & 21.34 & 1.87 \\
w/o skill library & 27.26 & 1.79 \\
w/o upstream correction & 25.26 & 1.95 \\
w/o primitive-level regularization & 21.54 & 0.61 \\
w/o mating-guided repair & 20.06 & 0.61 \\
\bottomrule\end{tabular*}}
\end{table}

\begin{table*}[htbp]
\centering
\caption{\textbf{Full pipeline versus the isolated agent.}}
\label{amsupp:tab3}
{\small\setlength{\tabcolsep}{3pt}\begin{tabular*}{\textwidth}{@{}l@{\extracolsep{\fill}}*{9}{r}@{}}\toprule &\multicolumn{4}{c}{Reconstruction}&\multicolumn{5}{c}{Assembly}\\\cmidrule(lr){2-5}\cmidrule(l){6-10}Setting & CD-R$\downarrow$ & F-R$\uparrow$ & IoU$\uparrow$ & NC$\uparrow$ & CD-A$\downarrow$ & F-A$\uparrow$ & Acc (\%)$\uparrow$ & IVR (\%)$\downarrow$ & IPR (\%)$\downarrow$ \\\midrule
\textbf{AmodalMate (full)} & \textbf{12.30} & \textbf{0.6211} & \textbf{0.5167} & \textbf{0.8497} & \textbf{184.15} & 0.2752 & \textbf{66.67} & \textbf{0.0010} & \textbf{6.67} \\
Single agent & 82.68 & 0.5286 & 0.4244 & 0.7662 & 273.16 & \textbf{0.3288} & 40.00 & 0.0705 & 16.67 \\\bottomrule\end{tabular*}}
\end{table*}

\begin{figure}[htbp]
\centering
\includegraphics[width=\columnwidth]{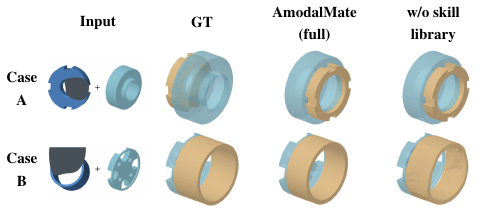}
\caption{\textbf{Full versus no skill library on the timed cases.} In Case A, both assemblies were accepted, although the no-skill run took 6.3 minutes longer. In Case B, only Full was accepted. GT and predictions share a camera and scale per row.}
\label{amsupp:fig4}
\end{figure}

\noindent\textbf{Inference cost.} The full pipeline and the no-library variant average 21.34 and 27.26 minutes per case, respectively, on separate cohorts (\cref{amsupp:tab4}). \Cref{amsupp:fig4} shows the two variants on the same inputs. In Case A, both assemble the parts correctly, but the full pipeline finishes 6.3 minutes sooner. In Case B, the full pipeline produces a correct assembly in 15.4 minutes, whereas the no-library variant takes 32.8 minutes and still fails to seat the part correctly.

\begin{figure*}[htbp]
\centering
\includegraphics[width=.78\textwidth]{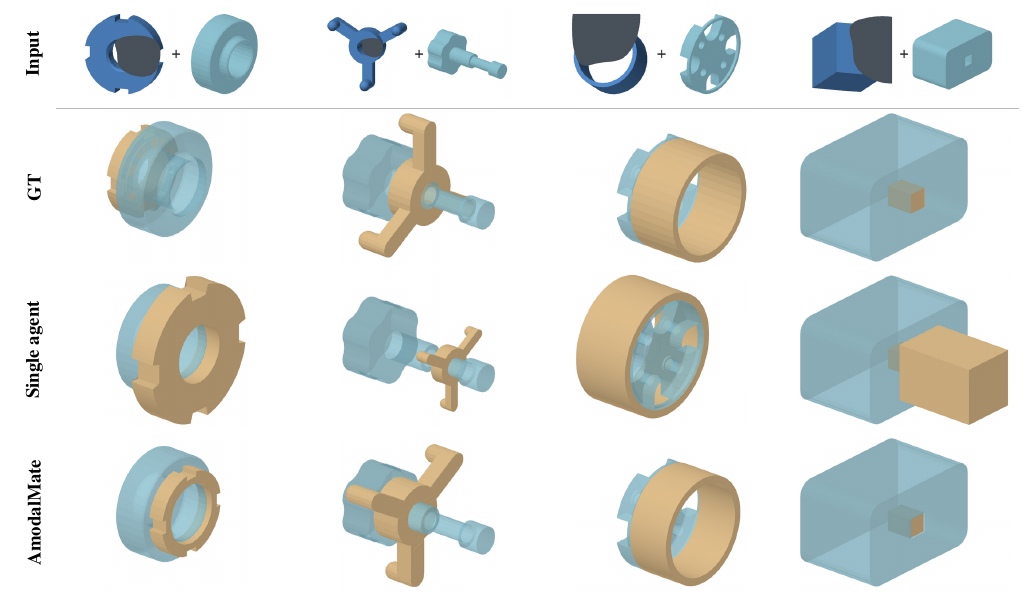}
\caption{\textbf{Qualitative comparison with the standalone agent on four benchmark pairs.} From top to bottom: input, ground truth, single-agent prediction, and AmodalMate. The single-agent prediction introduces a protruding block in the rightmost example and misplaces the arms in the second example from the left.}
\label{amsupp:fig3}
\end{figure*}

\begin{figure*}[htbp]
\centering
\includegraphics[width=0.78\textwidth]{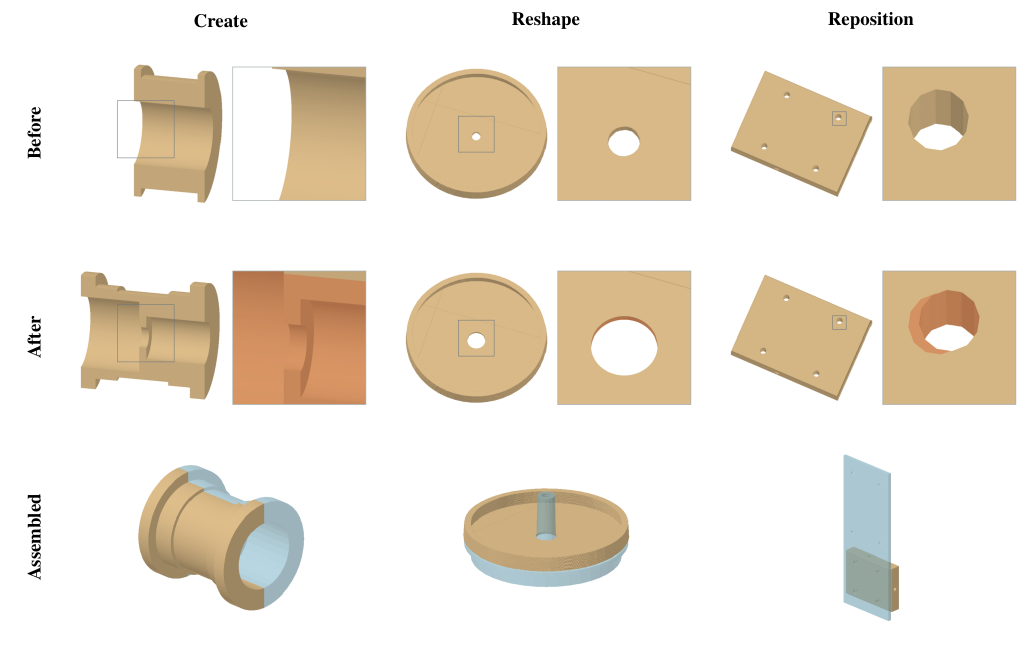}
\caption{\textbf{Local interface repairs on three correctly assembled pairs.} Columns show creation of an internal rib, enlargement of an existing bore, and repositioning of existing bores.}
\label{amsupp:fig6}
\end{figure*}

\noindent\textbf{Isolated single-agent assembly.} The standalone agent receives the same occluded image of $\mathcal{A}$ and the known mesh of $\mathcal{B}$ on the 30 ablation pairs. It has no access to the AmodalMate candidates, intermediate geometry, repair history, skill library or GT. It must construct and place $\mathcal{A}$ itself. We use GPT-6 Astra (medium effort; at most 12 turns, 6,000 output tokens per turn). We align the submitted $\mathcal{A}$ for reconstruction metrics and evaluate assembly in the submitted pose. The comparison is end to end; tools and compute are not matched. On the same 30 inputs, the full pipeline correctly assembles 20 pairs versus 12 for the standalone agent (\cref{amsupp:tab3}), a gain of 26.7 percentage points. The rightmost column of \cref{amsupp:fig3} illustrates why producing a mesh is not enough: the standalone agent adds a protruding block absent from the reference, whereas the full pipeline avoids this error and seats the part correctly.

\section{Local Interface Repairs}

\begin{figure}[htbp]
\centering
\includegraphics[width=\columnwidth]{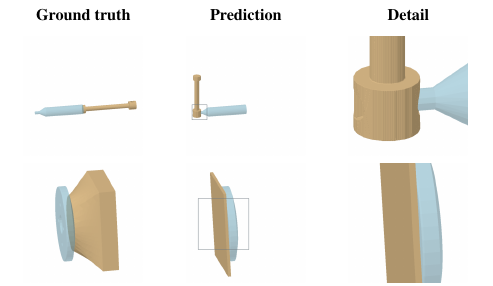}
\caption{\textbf{Failure cases: orientation (top) and seating (bottom).} Left to right: GT, submitted assembly, and a magnified view of the boxed region in the prediction. GT and prediction share a camera and scale.}
\label{amsupp:fig7}
\end{figure}

\noindent \Cref{amsupp:fig6} shows three successful assemblies. For each edit, we render the candidate part before and after repair from a fixed viewpoint. The inset enlarges the boxed region; orange marks a change in visible surface depth greater than 0.05 mm, not interpenetration. The bottom row shows the submitted pose.

\smallskip
\noindent\textbf{Create (left column).} The candidate half-shell has a constant inner radius in the mating region. Rebuilding its stepped profile creates a 5 mm-wide internal rib. At the rib midpoint, the inner radius decreases from 22.29 to 7.00 mm.

\smallskip
\noindent\textbf{Reshape (middle column).} The repair enlarges an existing bore. At $z=-1.3$ mm, its span along $x$ increases from 2.14 to 4.50 mm.

\smallskip
\noindent\textbf{Reposition (right column).} A local edit moves four existing bores without translating the part. For the bore at positive $x$ and $y$, the center offset at $z=0$ falls from 1.025 to 0.002 mm.

\section{Failure Cases}

\noindent\textbf{Orientation (\cref{amsupp:fig7}, top).} The long axes of $\mathcal{A}$ and $\mathcal{B}$ are nearly collinear in GT. In the prediction, $\mathcal{A}$ meets the opposite end of $\mathcal{B}$ almost at a right angle, as single-view occlusion leaves the mating end and axial orientation ambiguous.

\smallskip
\noindent\textbf{Seating (\cref{amsupp:fig7}, bottom).} The predicted target is flatter than the reference and sits on the opposite side of the mate, where upstream depth flattening and shallow contact overlap (IVR: 0.1444\%) slip past visual review.

\section{Alternative Agent Backbone}

\begin{table*}[t]
\centering
\caption{\textbf{Agent backbones on ten matched test pairs.} The cohort is drawn from the reference pipeline's success set. CD values are normalized distances multiplied by $10^3$; Acc is human-rated.}
\label{amsupp:tab6}
{\small\renewcommand{\arraystretch}{1.12}\setlength{\tabcolsep}{3.1pt}\begin{tabular*}{\textwidth}{@{}l@{\extracolsep{\fill}}*{9}{c}@{}}\toprule
 & \multicolumn{4}{c}{Reconstruction} & \multicolumn{5}{c}{Assembly} \\
\cmidrule(lr){2-5}\cmidrule(l){6-10}
Setting & CD-R$\downarrow$ & F-R$\uparrow$ & IoU$\uparrow$ & NC$\uparrow$ & CD-A$\downarrow$ & F-A$\uparrow$ & Acc (\%)$\uparrow$ & IVR (\%)$\downarrow$ & IPR (\%)$\downarrow$ \\\midrule
AmodalMate (GPT-6 Astra) & 9.65 & 0.6852 & 0.5680 & 0.8400 & 157.68 & 0.3414 & 100.00 & 0.0009 & 10.00 \\
AmodalMate (Gemini) & 10.78 & 0.7033 & 0.6593 & 0.8581 & 139.38 & 0.4482 & 100.00 & 0.0054 & 10.00 \\
\bottomrule\end{tabular*}}
\end{table*}

\begin{figure*}[t]
\centering
\includegraphics[width=.91\textwidth]{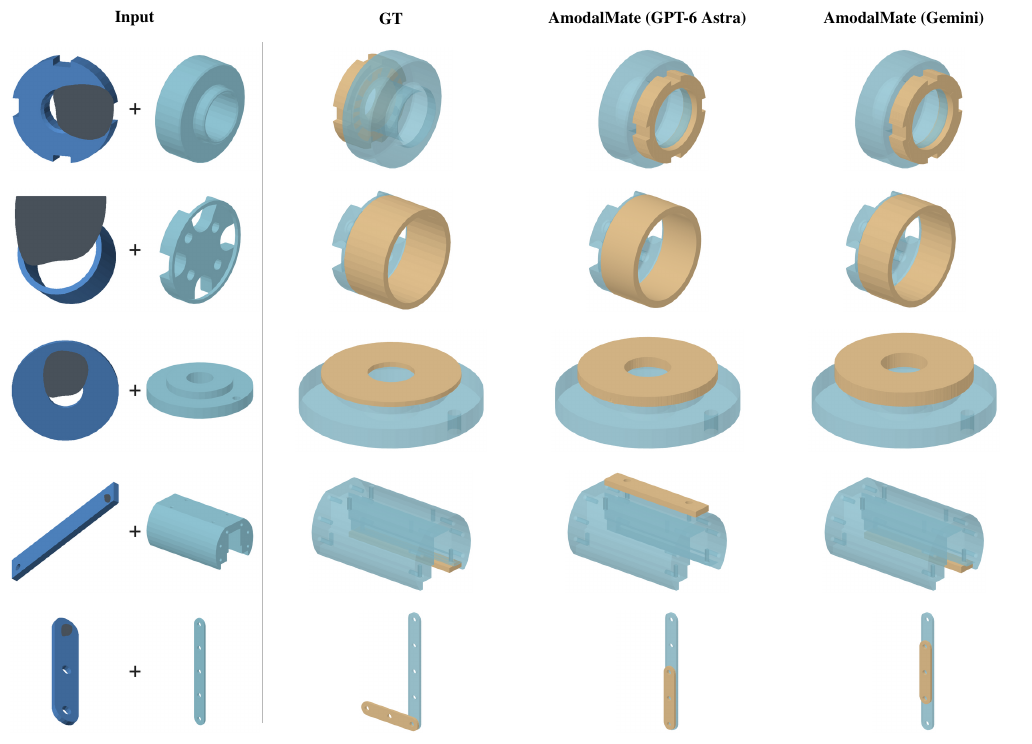}
\caption{\textbf{Assembly predictions with two agent backbones.} Each row shows the occluded target and its known mate, the ground-truth assembly, and the predictions from GPT-6 Astra and Gemini. All three assemblies in a row share the same view, scale, and crop. Tan denotes the target; blue denotes the mate.}
\label{amsupp:fig8}
\end{figure*}

\noindent\textbf{Setup.} We compare AmodalMate with its original GPT-6 Astra backbone against a variant that uses Gemini 4 Carbon (\texttt{gemini-4-carbon}\ifdefined\isArxivVersion\else; correcting the tier name in the LLM Usage Statement\fi) as the agent backbone. Both receive the same occluded image of target $\mathcal{A}$ and the mesh of its known mate $\mathcal{B}$. The Gemini variant uses the same geometry tools and the frozen library of 502 skills. It generates its own geometry and pose without access to the original prediction.

\noindent\textbf{Test cases and evaluation.} We evaluate ten part pairs spanning four Low, four Medium, and two Full interface occlusions using the metrics in \cref{sec:protocol} of the main paper (human-rated Acc is judged independently of internal review acceptance).

\noindent\textbf{Results.} In \cref{amsupp:tab6}, replacing GPT-6 Astra with Gemini 4 Carbon retains 100\% assembly accuracy and low interpenetration (10\% IPR, $\le 0.0054\%$ IVR), while achieving comparable or slightly stronger reconstruction and assembly distances. Visually (\cref{amsupp:fig8}), both backbones recover compatible interfaces and seat $\mathcal{A}$ cleanly onto $\mathcal{B}$, showing that AmodalMate transfers across frontier agent backbones without re-distilling the skill library or retuning prompts.

\clearpage
\endgroup

\end{document}